\documentclass[10pt,twocolumn,letterpaper]{article}
\usepackage[pagenumbers]{cvpr}
\usepackage{cuted} 
\usepackage{tikz}
\usetikzlibrary{arrows.meta,positioning}

\patchcmd{\abstract}
  {\vspace*{12pt}\noindent}
  {\vspace*{8pt}\setlength{\parskip}{0pt}\noindent}
  {}
  {\PackageError{acting-on-state}{Abstract spacing patch failed}{Review the CVPR abstract macro before updating this patch.}}

\usepackage{needspace}

\usepackage{placeins}

\definecolor{cvprblue}{rgb}{0.21,0.49,0.74}
\usepackage[breaklinks,colorlinks,allcolors=cvprblue]{hyperref}
\title{Boosting Compositional Generalization in VLAs with World Understanding from JEPA}
\author{%
  Miao Jin\textsuperscript{1,2}, Xin Zhou\textsuperscript{1},
  Zhaoyang Shi\textsuperscript{1,2}, Xinzhu Dong\textsuperscript{1,2},
  Wuxuan Gong\textsuperscript{1}, Chen Wei\textsuperscript{1}\\
  Xiaobo Liu\textsuperscript{3,1}, Guoping Du\textsuperscript{2},
  Jitong Huo\textsuperscript{2}, Pengbo Wang\textsuperscript{2},
  Weiran Xu\textsuperscript{2,*}\\[4pt]
  {\small \textsuperscript{1}ZigLeap Inc., China}\\
  {\small \textsuperscript{2}Beijing University of Posts and Telecommunications, China}\\
  {\small \textsuperscript{3}Beijing University of Technology, China}\\[2pt]
  {\small \textsuperscript{*}Corresponding author: Weiran Xu.}%
}
\newcommand{\mainresultstable}{%
\begin{table}[t]
\centering
\small
\setlength{\tabcolsep}{3pt}
\begin{tabular}{lrrrr}
\toprule
& & \multicolumn{3}{c}{Compositions} \\
\cmidrule(lr){3-5}
Representation & Atomic & Seen & Unseen & Pooled \\
\midrule
Frozen $\pi_{0.5}$ parent & 47.22 & 6.25 & 0.63 & 3.44 \\
VideoMAE & 42.78 & 1.25 & 1.25 & 1.25 \\
DreamDojo LAM & 52.11 & 6.25 & 1.88 & 4.06 \\
CD-LAM & 51.11 & 6.88 & 0.00 & 3.44 \\
\midrule
V-JEPA2 (8 frames) & \textbf{55.56} & \textbf{21.25} & \textbf{7.50} & \textbf{14.38} \\
\bottomrule
\end{tabular}
\caption{\textbf{Atomic and compositional success in RoboCasa (\%).} All representations condition the frozen parent's AE in \texttt{target} environments. Atomic trials: 180 for the parent, JEPA, and VideoMAE; 900 for latent-action encoders. Each composition group has 160 trials; Pooled combines both groups. Bold marks column maxima.}
\label{tab:main-results}
\label{tab:latent-action-encoders}
\end{table}
}

\newcommand{\inputresultstable}{%
\begin{table}[t]
\centering
\small
\setlength{\tabcolsep}{3pt}
\begin{tabular}{lrrr}
\toprule
Conditioning input & Atomic & Seen & Unseen \\
\midrule
Frozen parent & 47.22 & 6.25 & 0.63 \\
\midrule
\multicolumn{4}{l}{\textit{(a) Visual features and executed actions}} \\
Action history only & 50.56 & --- & --- \\
JEPA visual features only & 56.11 & --- & --- \\
SigLIP history memory & 48.44 & 11.63 & 2.88 \\
\midrule
\multicolumn{4}{l}{\textit{(b) Recent and randomly sampled context}} \\
Random-past frame pair & 45.56 & 3.75 & 0.00 \\
Most recent frame pair & 57.78 & 11.88 & 6.25 \\
\bottomrule
\end{tabular}
\caption{\textbf{Information content and temporal relevance (\%).} Panel (a) compares sixteen-frame V-JEPA1 input controls and a separate recurrent SigLIP control; (b) compares recent and random-past V-JEPA2 frame pairs. All retain the parent's current observation. SigLIP uses 50 trials per task; other rows use ten. Dashes indicate unevaluated groups. Architectures and training protocols are specified in Appendix~\ref{sec:implementation}.}
\label{tab:input-controls}
\end{table}
}

\newcommand{\additionalcheckpointstable}{%
\begin{table*}[t]
\centering
\small
\setlength{\tabcolsep}{5pt}
\begin{tabular}{lrrrrr}
\toprule
Direct-AE configuration & EMA step & Atomic /180 & Seen /160 & Unseen /160 & All /500 \\
\midrule
Frozen parent & --- & 85 (47.22) & 10 (6.25) & 1 (0.63) & 96 (19.20) \\
V-JEPA2, 2 frames & 29k & 104 (57.78) & 19 (11.88) & 10 (6.25) & 133 (26.60) \\
V-JEPA2, 2 frames & 50k & 96 (53.33) & 19 (11.88) & 6 (3.75) & 121 (24.20) \\
V-JEPA2, 4 frames & 35k & 106 (58.89) & 19 (11.88) & 9 (5.63) & 134 (26.80) \\
V-JEPA2, 4 frames & 58k & 111 (61.67) & 21 (13.13) & 8 (5.00) & 140 (28.00) \\
V-JEPA2, 8 frames & 21k & 101 (56.11) & 19 (11.88) & 11 (6.88) & 131 (26.20) \\
V-JEPA2, 8 frames & 27k & 100 (55.56) & 34 (21.25) & 12 (7.50) & 146 (29.20) \\
V-JEPA2, 16 frames & 26k & 110 (61.11) & 20 (12.50) & 11 (6.88) & 141 (28.20) \\
V-JEPA2, 16 frames & 37k & 101 (56.11) & 24 (15.00) & 11 (6.88) & 136 (27.20) \\
V-JEPA1, 16 frames & 36k & 104 (57.78) & 27 (16.88) & 16 (10.00) & 147 (29.40) \\
\midrule
V-JEPA1, merged history & 26k & 98 (54.44) & --- & --- & --- \\
V-JEPA1, merged history & 91k & 100 (55.56) & --- & --- & --- \\
\bottomrule
\end{tabular}
\caption{\textbf{Recent-window and accumulated-history results in target environments.} Entries give successful episodes, with percentages in parentheses. Each row is one evaluated checkpoint; scores are never combined across checkpoints. V-JEPA1 uses a different pretrained encoder. Its Layerwise KV-only history-merging interface also differs from the recent-window interfaces; the 26k best EMA and 91k latest EMA were evaluated only on atomic tasks. Initial scenes are not strictly matched across runs; Appendix~\ref{sec:implementation} details the protocols.}
\label{tab:additional-checkpoints}
\end{table*}
}

\newcommand{\pretrainenvironmentstable}{%
\begin{table}[t]
\centering
\small
\setlength{\tabcolsep}{3pt}
\begin{tabular}{lrrrr}
\toprule
Frames / EMA & Atomic & Seen & Unseen & All \\
\midrule
Parent & 84 & 10 & 3 & 97 \\
2 / 29k & 85 & 24 & 7 & 116 \\
4 / 35k & 101 & 24 & 4 & 129 \\
4 / 58k & 91 & 26 & 7 & 124 \\
8 / 27k & 95 & 34 & 12 & 141 \\
16 / 37k & 92 & 22 & 13 & 127 \\
\bottomrule
\end{tabular}
\caption{\textbf{Parent and V-JEPA2 direct-AE evaluation in pretrain environments.} Success counts out of 180 atomic, 160 seen, 160 unseen, and 500 total episodes. These evaluations retain the 50 task names and task-novelty groups of the target evaluations, using the pretrain environment split.}
\label{tab:pretrain-environments}
\end{table}
}

\newcommand{\pretraininputroutestable}{%
\begin{table}[t]
\centering
\small
\setlength{\tabcolsep}{3pt}
\begin{tabular}{lrrr}
\toprule
Conditioning & Atomic & Seen & Unseen \\
\midrule
Frozen parent & 46.67 & 6.25 & 1.88 \\
\midrule
\multicolumn{4}{l}{\textit{(a) V-JEPA1, sixteen-frame input}} \\
JEPA + executed actions & 52.22 & 16.25 & 9.38 \\
JEPA visual features only & 51.11 & 19.38 & 7.50 \\
Action history only & 48.89 & 13.75 & 4.38 \\
\midrule
\multicolumn{4}{l}{\textit{(b) V-JEPA2, two-frame routes}} \\
Direct AE & 47.22 & 15.00 & 4.38 \\
Masked VLM prefix & 45.56 & 11.88 & 4.38 \\
\bottomrule
\end{tabular}
\caption{\textbf{Input and route comparisons in pretrain environments (\%).} Every row uses 180 atomic episodes and 160 episodes per composition group. All retain the parent's current observations. The input branches in (a) are trained separately; (b) compares direct AE conditioning with a prefix whose direct AE access is masked. Encoder, optimization, and initial-scene differences are described in Appendix~\ref{sec:implementation}. These scores are separate from the target results in Table~2~(main paper).}
\label{tab:pretrain-input-routes}
\end{table}
}

\newcommand{\historyorganizationtable}{%
\begin{table}[t]
\centering
\small
\setlength{\tabcolsep}{3pt}
\begin{tabular}{lrrr}
\toprule
History organization & Atomic & Seen & Unseen \\
\midrule
Recent 8-frame window & 100/180 & 34/160 & 12/160 \\
Recurrent JEPA memory & 509/900 & 23/160 & 11/160 \\
Merged history, 26k & 98/180 & --- & --- \\
Merged history, 91k & 100/180 & --- & --- \\
\bottomrule
\end{tabular}
\caption{\textbf{Recent context and persistent history in target environments.} Entries report successes/trials. The recent window uses V-JEPA2; recurrent memory and similarity-based merging use V-JEPA1. All keep the parent policy frozen. Recurrent memory is evaluated at 93k EMA, with 50 episodes per atomic task; other reported groups use ten episodes per task. Dashes denote unevaluated groups. These are different interfaces and training histories, not a memory-only intervention on the recent-window model.}
\label{tab:history-organization}
\end{table}
}

\newcommand{\compositiontaskstable}{%
\begin{table*}[t]
\centering
\small
\setlength{\tabcolsep}{6pt}
\begin{tabular}{lrrlrr}
\toprule
\multicolumn{3}{c}{Seen compositions} & \multicolumn{3}{c}{Unseen compositions} \\
\cmidrule(lr){1-3}\cmidrule(lr){4-6}
Task & Parent & JEPA & Task & Parent & JEPA \\
\midrule
Deliver Straw & 0 & 2 & Arrange Bread Basket & 0 & 2 \\
Get Toasted Bread & 0 & 0 & Arrange Tea & 0 & 1 \\
Kettle Boiling & 0 & 3 & Bread Selection & 0 & 3 \\
Load Dishwasher & 0 & 1 & Categorize Condiments & 0 & 0 \\
Pack Identical Lunches & 0 & 1 & Cutting Tool Selection & 1 & 2 \\
Pre Soak Pan & 1 & 3 & Garnish Pancake & 0 & 2 \\
Prepare Coffee & 0 & 1 & Gather Tableware & 0 & 0 \\
Rinse Sink Basin & 0 & 2 & Heat Kebab Sandwich & 0 & 0 \\
Scrub Cutting Board & 0 & 3 & Make Ice Lemonade & 0 & 1 \\
Searing Meat & 0 & 0 & Pan Transfer & 0 & 0 \\
Set Up Cutting Station & 2 & 3 & Portion Hot Dogs & 0 & 1 \\
Stack Bowls Cabinet & 3 & 5 & Recycle Bottles By Type & 0 & 0 \\
Steam In Microwave & 0 & 3 & Separate Freezer Rack & 0 & 0 \\
Stir Vegetables & 1 & 2 & Waffle Reheat & 0 & 0 \\
Store Leftovers In Bowl & 1 & 3 & Wash Fruit Colander & 0 & 0 \\
Wash Lettuce & 2 & 2 & Weigh Ingredients & 0 & 0 \\
\midrule
Total & 10 & 34 & Total & 1 & 12 \\
\bottomrule
\end{tabular}
\caption{\textbf{Complete per-task compositional results in target environments.} Each task has ten episodes per model. JEPA is the eight-frame configuration used in Table~1~(main paper); all 32 composition tasks are included, including those with no successful episodes. Counts are aggregated by task; historical scene instances are not strictly paired across models.}
\label{tab:composition-task-results}
\end{table*}
}

\newcommand{\realworldtasktable}{%
\begin{table}[!htbp]
\centering
\small
\setlength{\tabcolsep}{3pt}
\begin{tabular}{lrrrr}
\toprule
& \multicolumn{2}{c}{Atomic-only} & \multicolumn{2}{c}{Mixed} \\
\cmidrule(lr){2-3}\cmidrule(lr){4-5}
Task & $\pi_{0.5}$ & JEPA & $\pi_{0.5}$ & JEPA \\
\midrule
Pepper: plate $\to$ table & 5/5 & 5/5 & 5/5 & 5/5 \\
Pepper: table $\to$ plate & 5/5 & 5/5 & 5/5 & 5/5 \\
Pepper: plate $\to$ plate & 5/5 & 5/5 & 5/5 & 5/5 \\
Tube: plate $\to$ table & 4/5 & 3/5 & 5/5 & 5/5 \\
Tube: table $\to$ plate & 3/5 & 4/5 & 4/5 & 4/5 \\
Tube: plate $\to$ plate & 4/5 & 5/5 & 4/5 & 5/5 \\
\midrule
Atomic total & 26/30 & 27/30 & 28/30 & 29/30 \\
Object exchange & 0/10 & 6/10 & 4/10 & 7/10 \\
\bottomrule
\end{tabular}
\caption{\textbf{Complete real-world task results.} Entries are successes/trials. Atomic-only uses atomic demonstrations; Mixed adds composite demonstrations. JEPA uses eight frames. Removing an object from a plate places it on the table; placing it into a plate starts from the table. Each object exchange combines removal, transfer between plates, and placement into a plate under one complete instruction.}
\label{tab:real-world-task-results}
\end{table}
}

\newcommand{\liberoresultstable}{%
\begin{table}[t]
\centering
\small
\setlength{\tabcolsep}{3pt}
\begin{tabular}{lrrrrr}
\toprule
Model & Spatial & Object & Goal & 10 & Avg. \\
\midrule
$\pi_{0.5}$ & 98.8 & 98.2 & \textbf{98.0} & 92.4 & 96.85 \\
JEPA (8 frames) & \textbf{99.0} & \textbf{98.4} & 97.6 & \textbf{95.6} & \textbf{97.65} \\
\bottomrule
\end{tabular}
\caption{\textbf{LIBERO task success (\%).} Our model uses 50 episodes per task. Avg. is the mean across the four suites.}
\label{tab:libero-results}
\end{table}
}

\newcommand{\realworldresultstable}{%
\begin{table}[!htbp]
\centering
\small
\setlength{\tabcolsep}{3pt}
\begin{tabular}{llrr}
\toprule
Training & Model & Atomic & Exchange \\
\midrule
Atomic & $\pi_{0.5}$ & 26/30 (86.67) & 0/10 (0) \\
Atomic & JEPA & 27/30 (90.00) & 6/10 (60) \\
\midrule
Mixed & $\pi_{0.5}$ & 28/30 (93.33) & 4/10 (40) \\
Mixed & JEPA & 29/30 (96.67) & 7/10 (70) \\
\bottomrule
\end{tabular}
\caption{\textbf{Real-world task success.} Entries are successes/trials (\%). Atomic training uses only atomic demonstrations; Mixed includes composite demonstrations. JEPA uses eight frames. Complete task results are in Table~\ref{tab:real-world-task-results}.}
\label{tab:real-world-results}
\end{table}
}

\newcommand{\temporalcontexttable}{%
\begin{table}[t]
\centering
\small
\setlength{\tabcolsep}{4pt}
\begin{tabular}{lrr}
\toprule
Context & Atomic & Composition \\
\midrule
\multicolumn{3}{l}{\textit{Recent windows (V-JEPA2)}} \\
2 frames & 53.33--57.78 & 7.81--9.06 \\
4 frames & 58.89--61.67 & 8.75--9.06 \\
8 frames & 55.56--56.11 & 9.38--14.38 \\
16 frames & 56.11--61.11 & 9.69--10.94 \\
\midrule
\multicolumn{3}{l}{\textit{Persistent history (V-JEPA1)}} \\
Recurrent memory & 56.56 & 10.63 \\
Similarity merging & 54.44--55.56 & --- \\
\bottomrule
\end{tabular}
\caption{\textbf{History extent and retention in target environments (\%).} Ranges cover both evaluated checkpoints per window or merging variant; they are observed score ranges, not confidence intervals. Composition pools the seen and unseen groups (320 episodes). Atomic evaluation uses 180 episodes, except recurrent memory (900). Merging has no composition evaluation. Complete checkpoint results and configuration differences are in Tables~\ref{tab:additional-checkpoints} and~\ref{tab:history-organization}.}
\label{tab:temporal-context}
\end{table}
}

\begin{document}
\maketitle
\begin{strip}
\centering
\includegraphics[width=0.70\linewidth]{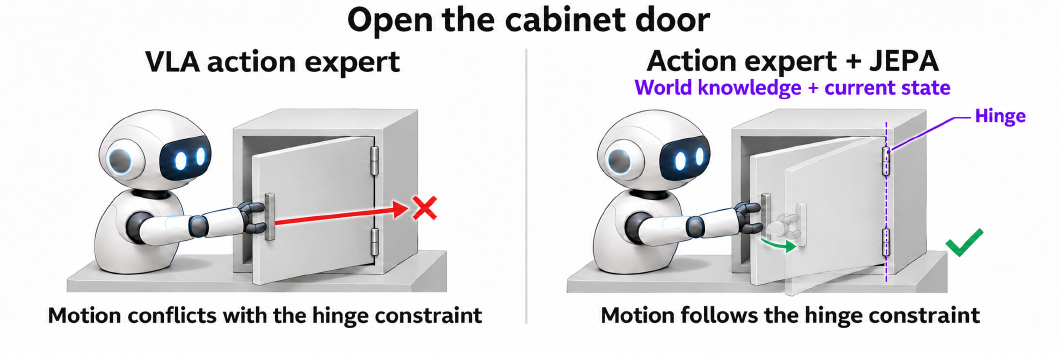}
\captionsetup{hypcap=false}
\captionof{figure}{\textbf{World understanding guides action generation.}
Given the same instruction and initial grasp, JEPA's world knowledge and task-state information guide motion consistent with the door's hinge and pose.}
\label{fig:teaser}
\captionsetup{hypcap=true}
\end{strip}

\begin{abstract}

Vision--language--action (VLA) models often rely on the current observation to generate actions. 
Yet generalizing learned skills to new compositions depends on what that observation alone may not reveal: how earlier actions have changed the task state and the condition of the next interaction. 
What can supply this missing information, and how should a policy use it?
In this paper, we study this question with the Joint Embedding Predictive Architecture (JEPA), which brings world knowledge from video pretraining and captures the current task state from recent observations. 
We supply JEPA representations to the action expert of a frozen $\pi_{0.5}$ policy and compare them with video-reconstruction and latent-action alternatives on atomic skills and their compositions in RoboCasa365. 
A clear pattern emerges: gains on atomic skills do not necessarily translate into gains on compositions.
While latent-action representations nearly match JEPA on atomic skills, only JEPA substantially improves pooled composition success, achieving roughly four times the baseline success rate.
Nor does added history alone explain these gains: longer observation windows bring no consistent benefit, randomly sampled past frame pairs underperform recent inputs, and action-history and conventional visual-memory controls fall short on atomic tasks.
Furthermore, injecting JEPA as a vision--language model prefix preserves most atomic-task gains but yields weaker compositional generalization than direct action-expert conditioning.
These findings suggest that compositional generalization benefits not merely from observation history, but from representations that combine pretrained world knowledge with the current task state and directly inform action generation.


\end{abstract}

\section{Introduction}
\label{sec:intro}


Vision--language--action (VLA) models have become a leading approach to general-purpose robotic manipulation~\cite{rt2,openvla,pi0,pi05}. Beyond executing individual skills, such policies are expected to generalize compositionally, executing novel combinations of previously learned skills~\cite{calvin,robocasa365}. As a task unfolds, earlier actions change the task state and the conditions for subsequent interactions. Effective execution therefore requires understanding object relations, interaction constraints, and action consequences. Several prominent VLAs use current images, language, and available proprioceptive inputs~\cite{openvla,pi0,pi05}. These may not fully reveal prior interactions or constraints on subsequent actions. For example, opening a cabinet door requires both recognizing its current pose and understanding how the hinge constrains its motion to generate a feasible action (Fig.~\ref{fig:teaser}). This raises the question of how to obtain such world knowledge and task-state information, and how to make them available during action generation.

Conditioning a policy on past observations~\cite{octo,roboflamingo} can reveal how the task state has changed, but additional history alone does not ensure that the policy acquires and uses the world knowledge needed for action generation. Predictive
video pretraining offers a promising source of such knowledge. V-JEPA learns
representations by predicting latent features of masked spatiotemporal
regions~\cite{vjepa,vjepa2}, and JEPA-VLA incorporates these representations into
robot policies, attributing their benefits to environment understanding and policy
priors~\cite{jepavla}. JEPA is therefore a natural candidate for the problem
considered here: its pretraining may supply world knowledge, while encoding recent
observations may capture the current task state. Whether this translates into
compositional generalization, and how such representations should be made available
during action generation, remain open.

In this paper, we examine both questions using a common base policy. 
We build on $\pi_{0.5}$~\cite{pi05}, which couples a VLM with a flow-matching action expert, and augment it with a pretrained V-JEPA~2 encoder~\cite{vjepa2}. 
The encoder extracts spatiotemporal features from recent observations; these features are combined with embeddings of the executed actions and supplied to the action expert through a trainable cross-attention module added to every AE layer (Fig.~\ref{fig:architecture}a). Both the encoder and the base policy
remain frozen, and only the added interface is trained. This design allows the same
policy to be conditioned on other video representations for comparison:
VideoMAE~\cite{videomae}, learned through pixel reconstruction, and the
latent-action encoders of DreamDojo~\cite{dreamdojo} and CD-LAM~\cite{cdlam},
learned from observed transitions. We evaluate on
RoboCasa365~\cite{robocasa,robocasa365}, reporting success separately on 18 atomic
tasks, 16 compositions included in adaptation training, and 16 unseen compositions.

The experiments yield three findings. \textbf{First, gains on atomic skills do not predict gains on compositions.} The latent-action encoders approach JEPA on atomic tasks (51.11\% and 52.11\% vs.\ 55.56\%) yet leave compositions at the base-policy level, whereas JEPA raises pooled composition success from 3.44\% to 14.38\%. \textbf{Second, these gains are not explained by additional observation history alone.} Encoding a randomly sampled past frame pair instead of the most recent pair reduces unseen-composition success from 6.25\% to 0.00\%; action history alone and a recurrent memory over the policy's SigLIP features~\cite{siglip} also fall short of JEPA, and longer observation windows bring no consistent improvement.
\textbf{Third, direct access by the action expert yields stronger compositional generalization.} With two-frame inputs, routing JEPA features through the VLM retains most of the atomic gain but lowers unseen-composition success from 6.25\%
to 1.88\%, although the two routes are not parameter-matched. Together, these findings indicate that the benefit of pretrained video representations for compositional generalization depends on what they encode, on their relevance to the current task state, and on how directly the action expert can access them.

We summarize our contributions as follows:
\begin{itemize}
    \item We compare the effects of different pretrained video representations on robot control. The results show that JEPA outperforms all three alternatives, VideoMAE, DreamDojo LAM, and CD-LAM, on both atomic and compositional tasks, with a more pronounced advantage on compositional tasks.
    \item We analyze the role of JEPA in action generation through controlled experiments. The results support the contribution of world knowledge encoded in its representations to atomic skill execution and compositional generalization. These gains cannot be explained by additional observation history alone.
    \item We compare injecting JEPA representations into the VLM with injecting them directly into the AE. Direct AE injection yields better atomic skill performance and stronger compositional generalization.
\end{itemize}

\section{Related Work}
\label{sec:related}

\paragraph{Vision--language--action models.}
Large-scale policies and datasets support generalist robot learning~\cite{rt1,octo,oxe}. PaLM-E supports embodied reasoning, while RT-2 and OpenVLA connect vision--language representations to robot actions~\cite{palme,rt2,openvla}. Diffusion Policy and $\pi_0$ generate continuous actions, with $\pi_0$ coupling a VLM to a flow-matching action expert~\cite{diffusionpolicy,pi0}; $\pi_{0.5}$ extends this design through heterogeneous co-training~\cite{pi05}. SpatialVLA, CoT-VLA, and NEO-VLA enrich action conditioning through spatial representations, visual goals, and intermediate visual computation, respectively~\cite{spatialvla,cotvla,neovla}.

\paragraph{Visual representations for control.}
Visual pretraining uses pixel reconstruction, self-distillation, or image--text alignment~\cite{mae,dinov2,siglip}. R3M, Voltron, MVP, and VC-1 investigate transfer to control~\cite{r3m,voltron,mvp,vc1}. For video, VideoMAE reconstructs the pixels of masked video patches~\cite{videomae}, whereas DreamDojo and CD-LAM learn continuous latent actions from observed transitions for world-model training~\cite{dreamdojo,cdlam}. We compare JEPA with VideoMAE and these latent-action encoders to examine their transfer to atomic and compositional control.

\paragraph{Predictive representations and video policies.}
I-JEPA and V-JEPA predict masked image or video representations in latent space~\cite{ijepa,vjepa}. V-JEPA~2 extends video pretraining and supports planning with a separately trained action-conditioned predictor~\cite{vjepa2}. JEPA-VLA studies environment understanding and policy priors through state-estimation and future-state-prediction probes~\cite{jepavla}. It integrates recent-frame V-JEPA~2 features through early fusion or gated cross-attention. La-JEPA jointly predicts future JEPA features and actions during training, while generating only actions at inference~\cite{lajepa}. Other video policies predict future images and actions~\cite{gr1} or convert generated video plans into actions~\cite{unipi}. We examine JEPA's compositional benefits and compare direct AE conditioning with VLM-mediated injection.

\paragraph{Compositional and long-horizon manipulation.}
CALVIN evaluates sequential manipulation, while VIMA tests generalization across object attributes and task templates~\cite{calvin,vima}. HULC and SayCan address long-horizon execution through hierarchical latent plans and language-level skill selection, respectively~\cite{hulc,saycan}, while RoboFlamingo integrates observation history in its policy head~\cite{roboflamingo}. We distinguish atomic execution from seen and unseen skill compositions to test whether stronger constituent skills translate into compositional gains.

\section{Problem Formulation}
\label{sec:state_view}

Given visual observations $o_t$, proprioception $q_t$, and an instruction $\ell$ at time $t$, a VLA policy predicts an action chunk of length $H$, $A_t=(a_t,\ldots,a_{t+H-1})$. We augment the policy with JEPA features extracted from recent observations, introducing them into either the vision--language model or the action expert. By varying the video encoder, temporal context, and injection route, we examine the effects of pretrained representations on atomic skill execution and compositional generalization.

We use \emph{world knowledge} to describe transferable regularities about object relations, interaction constraints, and action consequences. \emph{Task-state information} describes the conditions relevant to action during a particular execution. For example, a cabinet's hinge constrains feasible motion, while its current door pose affects subsequent actions. Together, these constitute the world understanding considered in this study. We make this information available to the policy through JEPA's latent representations, without explicit physical rules or additional task-state labels.

\section{World Understanding for Action Generation}
\label{sec:method}

\begin{figure*}[t]
\centering
\includegraphics[width=\textwidth]{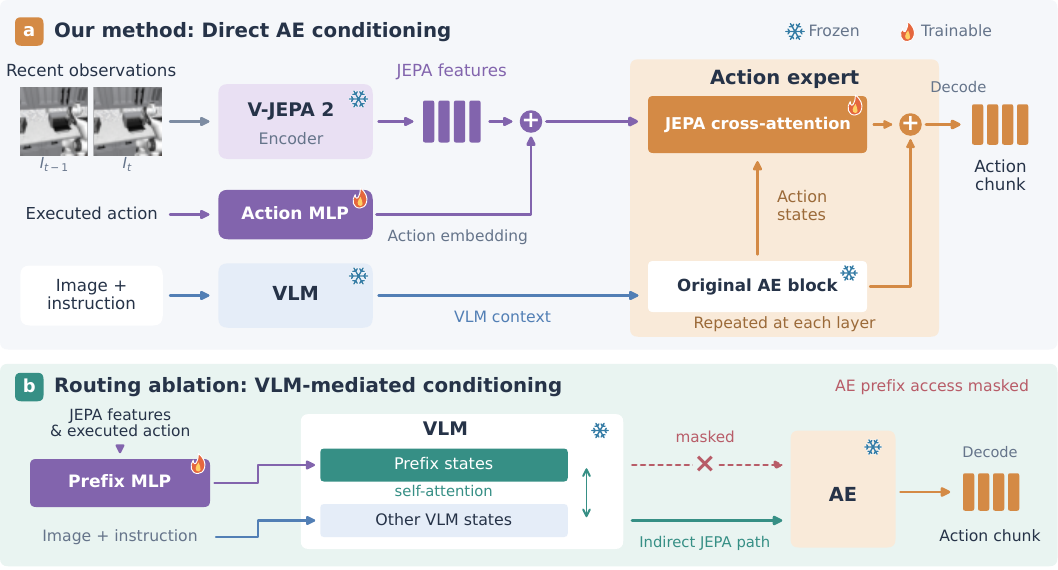}
\caption{\textbf{Our direct-AE method and a routing ablation.} Two-frame interfaces are shown. (a) Our method combines JEPA features with an executed-action embedding and directly conditions each AE layer through a trainable cross-attention residual after its original attention and FFN. (b) For the routing ablation, a trainable adapter maps concatenated JEPA features and the executed action into VLM prefix tokens. AE attention to prefix positions is blocked at every layer, so JEPA information reaches the AE only through the remaining VLM hidden states. VLM self-attention remains unchanged. The JEPA encoder and base VLA remain frozen.}
\label{fig:architecture}
\end{figure*}

Our method connects a pretrained JEPA encoder directly to the action expert of a base VLA policy through trainable interfaces (Fig.~\ref{fig:architecture}a). The encoder extracts spatiotemporal features from recent observations. The interfaces combine these features with executed-action information to provide additional conditioning for action generation. In the main RoboCasa study, we freeze the JEPA encoder and base VLA, and optimize only the added interfaces using demonstration actions as supervision. We use VLM-prefix configurations as routing ablations.

\subsection{JEPA Features from Recent Observations}

We build on $\pi_{0.5}$~\cite{pi05}, which combines a vision--language backbone with a flow-matching action expert. Let $\mathcal I_t$ denote the temporally ordered indices of a recent observation window available at time $t$. A frozen JEPA encoder~\cite{vjepa,vjepa2} jointly encodes its frames:
\begin{equation}
 Z_t=E_\phi\big((I_i)_{i\in\mathcal I_t}\big)
 \in\mathbb R^{N\times d_J},\qquad \max\mathcal I_t\leq t.
 \label{eq:jepa-features}
\end{equation}
Here, $N$ is the number of spatiotemporal tokens and $d_J$ their feature dimension. We use only the pretrained encoder branch and retain all spatiotemporal tokens, recomputing them at each policy decision. No recurrent latent is carried between decisions. We compare windows of 2, 4, 8, and 16 frames; their frame selection and executed-action alignment are specified in Appendix~\ref{sec:implementation}.

\subsection{Direct Action-Expert Conditioning}

We augment video features with aligned executed-action information. A two-layer MLP $g_\theta$ maps normalized action inputs to width $d_J$, and its output is added to the corresponding JEPA feature:
\begin{equation}
 F_{t,i}=Z_{t,i}+g_\theta(b_{t,i}),
 \label{eq:action-fusion}
\end{equation}
where $b_{t,i}$ is the action input associated with token $i$. In the two-frame configuration, all tokens share the embedding of the preceding executed action, $b_{t,i}=\bar a_{t-1}$. For longer windows, we concatenate the two executed actions aligned with each temporal tubelet, then broadcast their embedding over all spatial tokens in that tubelet.

We insert a trainable cross-attention module after the original attention and feed-forward block of every AE layer. At layer $j$, it takes the action states $\widetilde X^{(j)}$ as queries and the fused JEPA features $F_t$ as keys and values:
\begin{align}
 Q^{(j)}&=\widetilde X^{(j)}W_Q^{(j)},\nonumber\\
 K_t^{(j)}&=F_tW_K^{(j)},\qquad V_t^{(j)}=F_tW_V^{(j)},\nonumber\\
 R^{(j)}&=\operatorname{MHA}(Q^{(j)},K_t^{(j)},V_t^{(j)})W_O^{(j)},\label{eq:ae-reader}\\
 X^{(j)}&=\widetilde X^{(j)}+L^{-1/2}R^{(j)},\label{eq:ae-residual}
\end{align}
where $L$ is the expert depth. The attention output is linearly projected, scaled by $L^{-1/2}$, and added residually to the action states. Each layer has independent projection parameters. Attention in the added module is normalized over JEPA tokens only, independently of the original attention.

\subsection{VLM Routing Ablations}

To analyze the injection route, we map JEPA representations to an input prefix for the VLM. For the two-frame configuration in Fig.~\ref{fig:architecture}, we concatenate each JEPA feature with the preceding executed action and project it to the VLM width using a shared MLP:
\begin{equation}
 P_{t,i}=f_\theta([Z_{t,i};\bar a_{t-1}]).
 \label{eq:vlm-prefix}
\end{equation}
The prefix tokens precede the ordinary image and text inputs and participate jointly in bidirectional self-attention. In the unmasked configuration, the AE can access the hidden states at both prefix and ordinary input positions, retaining two paths through which JEPA information can reach action generation.

To examine the role of JEPA information transmitted through the VLM, we mask the AE's attention access to the JEPA prefix positions $\mathcal P$ (Fig.~\ref{fig:architecture}b):
\begin{equation}
 M^{\mathrm{AE}}_{u,k}=-\infty,\quad
 \forall\text{ action query }u,\quad k\in\mathcal P.
 \label{eq:ae-prefix-mask}
\end{equation}
The mask applies at every AE layer during both training and inference. VLM self-attention and AE access to ordinary input positions remain unchanged. JEPA information can then affect action generation only through ordinary VLM hidden states that have interacted with the prefix. This control distinguishes information routes; the retained states can still carry semantic, task-state, and dynamic information. Appendix~\ref{sec:implementation} specifies the configurations, initialization, and training settings.

\subsection{Learning and Execution}

For the frozen-base setup, we train only the added interfaces using the base policy's flow-matching objective~\cite{flowmatching,pi0}. For a demonstration chunk $A$, Gaussian noise $\epsilon\sim\mathcal N(0,I)$, and flow time $\tau$, we form $A^\tau=(1-\tau)A+\tau\epsilon$ and the target velocity $u^\star=\epsilon-A$. We minimize
\begin{equation}
 \mathcal L(\theta)=\mathbb E\big[
 \operatorname{MSE}_{\mathrm{valid}}\big(
 v_\theta(A^\tau,\tau;\mathcal C_t),u^\star\big)\big],
 \label{eq:flow-training}
\end{equation}
where $\operatorname{MSE}_{\mathrm{valid}}$ averages over all action coordinates at valid time steps within each sample. The conditioning $\mathcal C_t$ comprises the base policy inputs, JEPA features, and executed-action context. At inference, the policy generates an action chunk and replans from updated observations after executing part of it. Appendix~\ref{sec:implementation} provides the training and execution details.

\section{Experiments}
\label{sec:experiments}

\begin{figure*}[t]
  \centering
  \includegraphics[width=\textwidth]{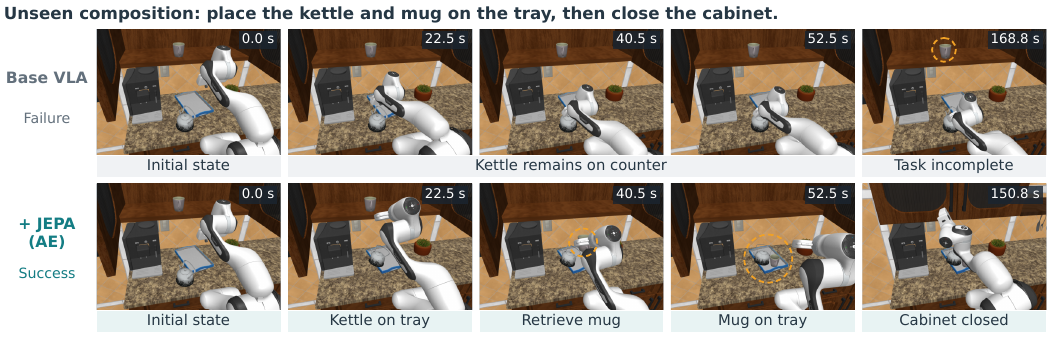}
  \caption{\textbf{Qualitative comparison on an unseen composition.} Real RoboCasa rollouts start from the same scene and initial observations. The first four columns show matched simulation times; the last shows each policy's actual endpoint. The base policy leaves the kettle on the counter, whereas the JEPA-conditioned policy completes both transfers and closes the cabinet. Dashed circles highlight the mug and tray.}
  \label{fig:qualitative}
\end{figure*}

\mainresultstable
We evaluate JEPA on atomic skills and task compositions, then examine the information it supplies and how that information reaches action generation.

\subsection{Experimental Setup}
\label{sec:setup}

\paragraph{Tasks and evaluation.}
We use RoboCasa365's official partition~\cite{robocasa,robocasa365}: 18 atomic tasks, 16 seen compositions, and 16 unseen compositions. Adaptation includes the evaluated atomic and seen tasks but excludes unseen compositions. Main results use \texttt{target} environments; \texttt{pretrain} environments are evaluated separately in Appendix~\ref{sec:checkpoint-sensitivity}. We report atomic, seen, unseen, and pooled composition success. Unless otherwise noted, each task has ten evaluation episodes; atomic evaluations of latent-action encoders use 50.

\paragraph{Models and training.}
We train the added conditioning interfaces on RoboCasa365's \texttt{pretrain-human} demonstrations, keeping the $\pi_{0.5}$ base policy and pretrained encoders frozen. We compare JEPA with VideoMAE~\cite{videomae}, based on video pixel reconstruction, and DreamDojo LAM~\cite{dreamdojo} and CD-LAM~\cite{cdlam}, based on latent-action modeling. The main table reports eight-frame V-JEPA2 results. Subsequent experiments analyze representation content, temporal context, and injection location. Detailed training and evaluation configurations are provided in Appendix~\ref{sec:implementation}.

\subsection{Atomic and Compositional Performance}
\label{sec:main-results}
\label{sec:encoder-results}

As shown in Table~\ref{tab:main-results}, JEPA improves both atomic skill execution and compositional performance. Compared with the frozen base policy, atomic success rises from 47.22\% to 55.56\%, seen-composition success from 6.25\% to 21.25\%, and unseen-composition success from 0.63\% to 7.50\%. These gains extend from individual skills to skill combinations absent from adaptation training. Across the 32 composition tasks, JEPA has a higher observed success rate on 20 tasks and ties the parent on the remaining 12. Complete per-task results are reported in Table~\ref{tab:composition-task-results}.

The number of compositions with at least one successful episode increases from 7 to 21: from 6 to 14 among seen tasks and from 1 to 7 among unseen tasks. Thus, the aggregate gain includes successful execution on tasks for which the base policy records no success. Nevertheless, nine unseen compositions remain unsolved in these evaluations. The result demonstrates broader observed task coverage while leaving substantial scope for improving generalization to new combinations.

JEPA outperforms VideoMAE, DreamDojo LAM, and CD-LAM on atomic tasks, with a more pronounced advantage on compositions. The three controls achieve 1.25\%--4.06\% pooled composition success, compared with 14.38\% for JEPA. Both latent-action encoders improve atomic performance but remain close to the base policy on compositions; VideoMAE does not exceed the parent on atomic or pooled compositional success. These results indicate that video reconstruction or transition modeling alone does not ensure corresponding gains in compositional generalization.

Figure~\ref{fig:qualitative} provides a qualitative comparison on an unseen composition. The JEPA-conditioned policy places the kettle and mug on the tray and closes the cabinet, whereas the base policy does not complete the first transfer.

\begin{figure*}[t]
\centering
\includegraphics[width=\textwidth]{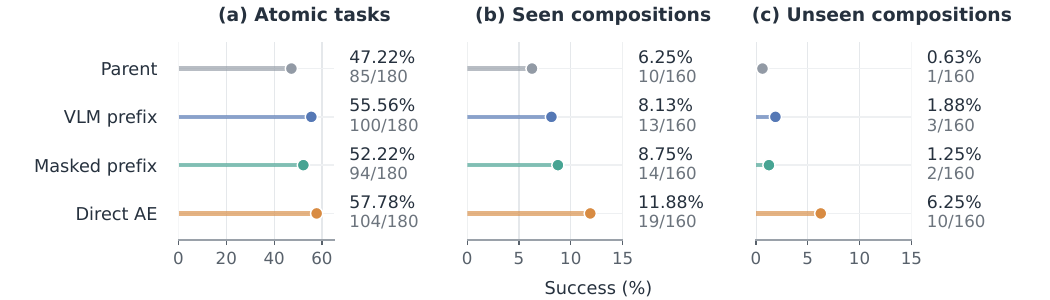}
\caption{\textbf{Information routes into action generation.} All JEPA routes use two-frame inputs. Blocking the AE's access to JEPA prefix positions retains an atomic benefit over the parent, while direct AE conditioning gives the strongest results across task groups. Points show success rates; labels give successful episodes out of 180 atomic or 160 composition trials. Both composition panels share the same axis range. Interface and training details are in Appendix~\ref{sec:implementation}.}
\label{fig:route-results}
\end{figure*}

\subsection{Representation Content and Temporal Context}
\label{sec:input-results}
\label{sec:history-results}

\inputresultstable
The following comparisons examine visual content, temporal relevance, and history retention. They use the encoder and input configurations specified below; all retain the base policy's current observations.

\paragraph{Visual information and action history.}
Using the sixteen-frame V-JEPA1 interface, we separately train configurations with JEPA features alone or executed actions alone. The JEPA-only branch reaches 56.11\% atomic success, compared with 50.56\% for the action-history-only branch. Our SigLIP-based recurrent control~\cite{siglip} reaches 48.44\% (Table~\ref{tab:input-controls}a). These results support the contribution of JEPA's representation content to action generation: action history and conventional visual history do not reproduce the same atomic skill gains. The visual-only branch also outperforms the action-only branch on seen and unseen compositions in \texttt{pretrain} environments (Table~\ref{tab:pretrain-input-routes}a).

\paragraph{Temporal relevance.}
We compare recent observations with randomly sampled past observations to examine their relevance to the current task state. Both configurations use V-JEPA2 to encode an adjacent frame pair, sampled either at the current decision or at a random earlier time. Recent pairs achieve 57.78\% atomic and 6.25\% unseen-composition success, compared with 45.56\% and 0.00\% for random past pairs (Table~\ref{tab:input-controls}b). This difference supports the importance of temporal relevance: among historical inputs, representations more closely related to the current task state are more useful for action generation.

\temporalcontexttable
\paragraph{History extent and retention.}
Table~\ref{tab:temporal-context} summarizes all evaluated V-JEPA2 windows of 2, 4, 8, and 16 frames, together with persistent-history alternatives. The atomic and compositional rankings differ: four frames attain the highest atomic success, whereas the eight-frame model used in the main comparison reaches the highest pooled composition success, 14.38\%. Increasing the window to sixteen frames does not consistently improve performance. More observations therefore do not translate into a monotonic gain.

Persistent history also offers no uniform advantage. Recurrent JEPA memory reaches 56.56\% atomic success, slightly above the eight-frame model's 55.56\%, but lower pooled composition success (10.63\% versus 14.38\%). This compositional difference is mainly in seen tasks; unseen success differs by only one episode. Similarity-based history merging reaches 54.44\%--55.56\% atomic success and has no composition evaluation. Together, these results show that a recent window retains compositional gains without persistent state. Encoder, interface, and training differences remain relevant to the comparison.

\begin{figure*}[t]
  \centering
  \includegraphics[width=\textwidth]{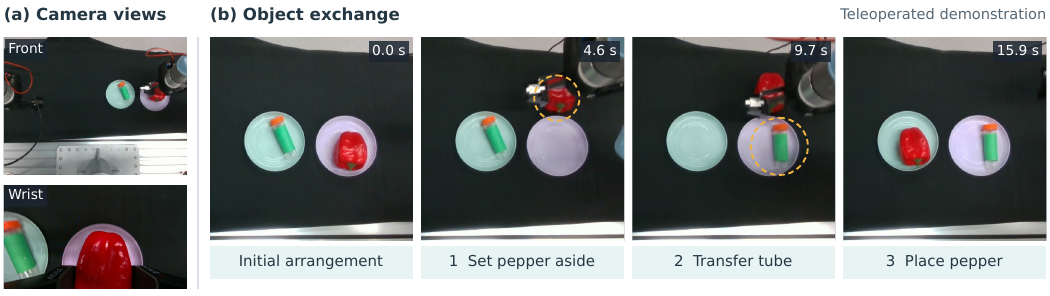}
  \caption{\textbf{Real-world workspace and task demonstration.} Front and wrist observations (left) and four stages of a teleoperated object exchange (right). The pepper is temporarily placed on the table, the tube is transferred to the purple plate, and the pepper is placed in the green plate. Times are relative to the first selected frame.}
  \label{fig:real-world-task}
\end{figure*}

\subsection{Effect of Injection Location}
\label{sec:injection-results}

In \texttt{target} environments, we compare three routes with two-frame JEPA inputs: direct AE conditioning, VLM-prefix injection, and a prefix with direct AE access masked. Direct AE conditioning performs best across all three task groups (Fig.~\ref{fig:route-results}). Unseen-composition success reaches 6.25\%, compared with 1.88\% for VLM-prefix injection. The masked prefix retains 52.22\% atomic success, above the base policy's 47.22\%.

The retained benefit shows that useful JEPA information reaches the AE through ordinary VLM states. The stronger direct-AE results support making JEPA's world understanding available during action generation. Interface capacity and training histories differ across routes (Appendix~\ref{sec:implementation}).

\subsection{Evaluation on LIBERO}
\label{sec:transfer}

\liberoresultstable
We conduct supplementary experiments on LIBERO~\cite{libero} to assess JEPA conditioning on additional simulated manipulation tasks. We train the added conditioning modules using the LIBERO base policy and task demonstrations. Task settings and training configurations are provided in Appendix~\ref{sec:auxiliary-implementation}.

With 50 episodes per task, our eight-frame JEPA model achieves 97.65\% average success across the four suites, compared with 96.85\% for $\pi_{0.5}$\footnote{Baseline results: \url{https://github.com/Physical-Intelligence/openpi/tree/main/examples/libero}.} (Table~\ref{tab:libero-results}). The largest gain is on LIBERO-10, from 92.4\% to 95.6\%. Spatial and Object success remain near ceiling, while Goal is 0.4 percentage points lower. These results extend the observed benefits of JEPA conditioning beyond RoboCasa.

\subsection{Real-World Experiments}
\label{sec:real-world}

\paragraph{Tasks and protocol.}
We evaluate $\pi_{0.5}$ and our eight-frame JEPA model on a UR7e manipulator with front and wrist RGB cameras. Atomic tasks involve a pepper and a tube, with three operations per object: removing it from a plate to the table, placing it into a plate, and transferring it between plates. Object exchange combines these operations under one instruction: remove the first object to the table, transfer the second into the vacated plate, then place the first into the other plate. Figure~\ref{fig:real-world-task} illustrates the workspace and a teleoperated demonstration. We compare training with atomic demonstrations alone and with both atomic and composite demonstrations. The real-world JEPA branch adapts both the AE and its interface, keeping the VLM and JEPA encoder frozen (Appendix~\ref{sec:auxiliary-implementation}). Each model receives five trials for each of the six atomic tasks and ten exchange trials in each training setting.

\realworldresultstable
\paragraph{Results.}
Table~\ref{tab:real-world-results} shows similar aggregate atomic performance but higher exchange success for JEPA in both settings. With only atomic demonstrations, JEPA completes six of ten exchanges, whereas the baseline completes none. With mixed demonstrations, baseline exchange success reaches 40\%, while JEPA reaches 70\%. The observed advantage is therefore more pronounced when several operations must be completed in sequence, including when composite demonstrations are absent from training.

The per-task results help interpret this difference (Table~\ref{tab:real-world-task-results}). Both models complete all pepper atomic trials in both training settings. Tube atomic success is 11/15 versus 12/15 with atomic demonstrations alone, and 13/15 versus 14/15 with mixed demonstrations. The larger exchange gap therefore coexists with similar success on the constituent tasks when evaluated in isolation. Exchange success is higher for both policies in the mixed-demonstration setting, while JEPA also completes exchanges without such demonstrations.

\paragraph{Behavioral observations.}
The baseline exhibits repeated back-and-forth movements without advancing the exchange task. JEPA failures mainly involve tube grasping. Tube manipulation also encounters table contact that triggers a protective stop. These observations provide behavioral context for the performance difference and are consistent with JEPA helping the policy sustain progress through a sequence of operations.

\section{Discussion}
\label{sec:discussion}

\paragraph{World understanding for action generation.}
Our results support world understanding as a useful complement to the vision-language context available to an action expert. JEPA transfers more effectively than the compared reconstruction and latent-action representations, while temporal controls show that observation history alone cannot account for its gains. Together, these findings point to the content and relevance of the representation. Transferable interaction knowledge may help the action expert relate object interactions to the current task state when generating actions. The different rankings of atomic and compositional performance further indicate that success at constituent skills does not fully predict success at combining them.

\paragraph{Access to knowledge shapes its use.}
The atomic benefit retained through the masked VLM route indicates that useful JEPA information can still reach the action expert indirectly. Residual pathways may preserve part of this information, although the experiments do not isolate that mechanism. Direct AE conditioning yields stronger atomic and compositional performance, supporting the use of JEPA's world understanding directly during action generation. The practical implication is to make these representations available where they can inform the movements required by the current interaction. This complements the environment-understanding and policy-prior account of JEPA-VLA~\cite{jepavla} with evidence about representation choice, temporal relevance, and information routing.

\Needspace{24\baselineskip}
\paragraph{Limitations.}
Unseen-composition success remains low, and aggregate success does not distinguish stronger constituent execution from improved transitions between skills (Appendix~\ref{sec:composition-diagnostic}). Differences in pretraining, interface capacity, and optimization history limit causal attribution to individual design choices. The experiments also do not separate world knowledge from task-state information. The current mechanistic evidence is concentrated on RoboCasa.

\section{Conclusion}
\label{sec:conclusion}

We investigate whether JEPA representations can supply the world understanding needed for action generation in VLA policies. JEPA outperforms the compared video representations on atomic and compositional tasks, with a more pronounced advantage on compositions. Representation and history controls indicate that additional historical inputs alone are insufficient to explain these gains. Direct AE conditioning also yields stronger compositional generalization than VLM-prefix injection. Together, these findings provide empirical support for JEPA as a source of world understanding useful for action generation, and indicate that supplying this information directly to the action expert is an effective way to use it.

\clearpage
\section*{LLM Usage Statement}
OpenAI Codex assisted with drafting and editing the manuscript. The robot illustration in Figure~\ref{fig:teaser} was created using OpenAI's image-generation tool. The authors are responsible for the paper's scientific claims, citations, results, and interpretations.
\clearpage
\appendix
\section{Implementation and Evaluation Details}
\label{sec:implementation}

\subsection{Encoder and Temporal Inputs}

\paragraph{Encoder and preprocessing.}
Our V-JEPA~2 configurations use the encoder of \path{facebook/vjepa2-vith-fpc64-256}, pinned to the following revision:\par
{\footnotesize\noindent\texttt{b5eac8703e3efdc1547fbb6ddfbeb133dc0bdee5}.}\par We load only the encoder and exclude the predictor. The encoder runs in FP32 and evaluation mode. Base-camera RGB images are resized to a short side of 256 with antialiased bilinear interpolation, center-cropped to $224\times224$, and normalized with the checkpoint statistics. The encoder uses $16\times16$ spatial patches and two-frame temporal tubelets. Its positional configuration is adapted to the supplied clip, giving $N=196k/2$ tokens of width 1280 for $k$ frames. All frames are jointly encoded in one forward pass. We neither repeat frames to reach the pretraining length nor pool away spatial or temporal tokens. The V-JEPA~1 configuration is identified separately in the results.

\paragraph{Temporal inputs and executed actions.}
We compare temporal-context configurations with 2, 4, 8, and 16 frames. The main eight-frame model uses observations $I_{t-8},\ldots,I_{t-1}$ and executed actions $a_{t-8},\ldots,a_{t-1}$. The current image remains available to the base VLA. The actions use the parent's coordinate order, normalization statistics, and padding to 32 dimensions. No future observation or unexecuted predicted control is supplied to the contextual interface.

For the main eight-frame model, consecutive action pairs form 64-dimensional vectors. A bias-free $64\rightarrow256\rightarrow1280$ MLP with SiLU activation embeds each pair, and its output is added to the corresponding tubelet's 196 spatial tokens. The resulting feature counts are 196, 392, 784, and 1,568 for 2, 4, 8, and 16 frames.

The online buffer records the pre-action image and actual command only after a successful environment step; offline loading follows the same indices. Episode boundaries reset the buffer. Until the required observation window is available, the base policy generates actions without the contextual interface. With replanning every five controls, the main eight-frame model first uses the contextual interface at $t=10$.

\subsection{Conditioning Interface and Objective}

\paragraph{Action-expert readers.}
The direct-AE interface has 18 readers, each using 1024-dimensional action states, eight query heads, one key/value head, and head dimension 256. Readers follow the full parent attention and feed-forward block. They use separate softmax normalization over JEPA tokens and residual scale $1/\sqrt{18}$. No extra normalization, rotary encoding, or learned gate is added. All interface weights are freshly initialized with seed 17; reader output projections are scaled by 0.01. The main eight-frame interface contains 87,638,016 trainable parameters.

\paragraph{Training objective.}
Equation~7~(main paper) uses the base policy's flow-matching supervision. For the demonstration action chunk $A$, the noisy input is $A^\tau=(1-\tau)A+\tau\epsilon$ and the target velocity is $u^\star=\epsilon-A$, with $\epsilon\sim\mathcal N(0,I)$. The precise loss reduction is
\begin{equation}
 \mathcal L(\theta)=\mathbb E\left[
 \frac{\sum_{h=1}^{H}m_h\|v_\theta(A^\tau,\tau;\mathcal C_t)_h-u^\star_h\|_2^2}
 {d_a\sum_{h=1}^{H}m_h}\right],
 \label{eq:flow-training-reduction}
\end{equation}
where $m_h$ excludes padded time steps. The error is averaged over the valid time steps and the full padded action width, $d_a=32$ in RoboCasa; padded action coordinates are not separately masked. The RoboCasa chunk length is $H=50$. RoboCasa adaptation optimizes only the added interface parameters $\theta$. For VLM prefix conditioning, gradients pass through the frozen VLM to the trainable prefix projection.

\subsection{Training and Execution}

\paragraph{Adaptation data.}
Our direct-AE and VLM-prefix interfaces use \texttt{pretrain-human} demonstrations from 300 tasks (65 atomic and 235 composite), split into 31,432 training and 611 validation trajectories. All 18 evaluated atomic tasks and 16 seen compositions occur in the training split; none of the 16 unseen compositions occurs in either split. Only the conditioning interface is adapted; the pretrained encoder and base policy remain frozen.

\Needspace{6\baselineskip}
\paragraph{RoboCasa optimization and execution.}
The RoboCasa direct-AE runs use AdamW~\cite{adamw} with $\beta=(0.9,0.95)$, $\epsilon=10^{-8}$, zero weight decay, global batch size 256 across eight devices, and gradient-norm clipping at 1.0. The learning rate peaks at $10^{-4}$ after 500 warmup updates and follows cosine decay to 0.1 times the peak over a planned 100k-update schedule. Flow time is sampled as $\tau=0.001+0.999b$, where $b\sim\mathrm{Beta}(1.5,1)$. Trainable parameters have an exponential moving average with decay 0.999. Checkpoints and validation evaluations are recorded every 1k updates; checkpoint labels denote actual updates rather than the planned schedule length. The main eight-frame run uses 256 validation records.

Inference starts from a Gaussian-noise action chunk and uses ten Euler integration steps from $\tau=1$ to $\tau=0$. Within each decision, the parent VLM context and JEPA keys/values are cached across these steps and recomputed from updated observations at the next decision. Cache identity includes episode, decision, and parameter version. This reuse does not retain a learned latent across decisions. Prefix training cannot reuse a detached VLM context during its backward pass, since gradients must reach the input projection. The rollout predicts 50-step chunks and executes the first five controls before replanning.

\subsection{Comparison Configurations}

\paragraph{VLM-prefix conditioning.}
The evaluated VLM-prefix MLP has widths $1312\rightarrow2048\rightarrow2048$, GELU activation, biases, and 6,885,376 trainable parameters. Its outputs occupy positions 0--195 before the ordinary VLM tokens, which shift by 196 positions. With no valid contextual input, ordinary tokens retain their original positions. Prefix runs use a peak learning rate of $10^{-3}$, global batch size 256, 500 warmup updates, and the same schedule shape. Their validation set contains 1,833 fixed records from early, middle, and late positions in 611 held-out trajectories across 300 tasks.

The AE-masked prefix removes visibility of the first 196 key positions at every AE layer, in both the full training pass and cached inference. It preserves VLM self-attention and the positions of ordinary tokens relative to the unmasked prefix. The masked run initializes its four MLP tensors from the unmasked prefix's 47k EMA checkpoint, starts a new optimizer and step counter, and is evaluated after 25k additional updates. The direct-AE 29k, unmasked-prefix 20k, and masked-prefix 25k comparisons therefore differ in interface capacity, learning rate, validation protocol, and initialization; they are not matched interventions on injection location.

\paragraph{Alternative video representations.}
VideoMAE uses a frozen pretrained VideoMAE-base encoder with 16 frames, $I_{t-15},\ldots,I_t$, and the latest executed action $a_{t-1}$. It supplies 1,568 tokens of width 768 to a direct-AE interface with 82,780,160 trainable parameters. The evaluated checkpoint is 30k EMA. Unlike the past-sixteen JEPA configuration, this input includes the current frame and uses a single action embedding. DreamDojo LAM and CD-LAM encode observed transitions as 32-dimensional latent-action means. For CD-LAM implementation details, we refer to the authors' repository at the following revision:\par
{\footnotesize\noindent\texttt{5540960839b03b56f96f190e85a316aeeb071406}.}\par Their interfaces have 85,476,864 trainable parameters and retain up to 200 projected tokens; the evaluated checkpoints are 27k and 50k EMA, respectively.

\paragraph{Input-content controls.}
The visual-only and action-history-only controls are separately trained branches of the same recent-sixteen-frame interface. The visual branch uses V-JEPA1 features from $I_{t-16},\ldots,I_{t-1}$ and disables the action embedding. The action branch uses the corresponding sixteen executed actions and skips JEPA encoding during both training and inference. Both retain the parent's current image and robot state and use a planned 50k-update schedule. Their evaluated EMA checkpoints are 14k (visual) and 16k (actions), with 101/180 and 91/180 atomic successes. The random-past adjacent-pair control uses pretrained V-JEPA2 at 21k EMA and obtains 82/180 atomic, 6/160 seen, and 0/160 unseen successes. Its recent-pair counterpart is the two-frame 29k configuration in Table~\ref{tab:additional-checkpoints}. The visual-only and action-only checkpoints also have complete 500-episode evaluations in \texttt{pretrain} environments, reported in Table~\ref{tab:pretrain-input-routes}. The full V-JEPA1 visual--action reference uses the sixteen-frame 36k EMA checkpoint. These independently trained branches differ in optimization history and initial evaluation scenes.

\paragraph{SigLIP history control.}
This control uses the frozen parent's native SigLIP~\cite{siglip} vision transformer and multimodal projector to encode each current base-camera frame into $256\times2048$ tokens. At every control step, these features and the executed action update a recurrent memory with 256 slots of width 1024; the AE reads the prior memory before the update. Only the memory writer, reader, initial state, and action-history encoder are trained; the parent vision encoder, projector, VLM, and AE remain frozen. The input is one frame per write, with stride one and TBPTT length 16, rather than a sixteen-frame video input. The evaluated 100k EMA checkpoint uses RoboCasa 1.0.0 and 50 episodes per task (seeds 7--56). It achieves 436/900 atomic, 93/800 seen-composition, and 23/800 unseen-composition successes, with zero execution errors. This recurrent architecture and its training history differ from the recent-window JEPA interfaces.

\paragraph{Accumulated-history comparison.}
The Layerwise KV-only variant accumulates V-JEPA1 clip features rather than retaining every raw frame. It uses 16-frame clips, candidate stride eight, and at most ten stored clip representations. Once the bank is full, a new clip is combined with its most similar stored representation using a count-weighted cumulative merge. Reads precede writes, and no FIFO deletion is used. This history organization differs both from the recent-window interfaces and from learned recurrent-slot memory. The 26k and 91k EMA checkpoints have atomic evaluations only (Table~\ref{tab:history-organization}). We additionally evaluate an archived recurrent V-JEPA1 memory interface (93k EMA) that keeps both the parent and encoder frozen. It updates 256 slots of width 1024 from sixteen-frame clips and executed actions at stride eight, with reads preceding writes and no learned gate. Its target evaluations comprise 900 atomic episodes and 160 episodes per composition group, all completed without execution errors. This frozen-parent variant is distinct from the later action--memory joint-training model. Table~\ref{tab:history-organization} reports its results. Encoder, interface, and optimization differences preclude a single-factor interpretation of these history comparisons.

\subsection{Evaluation Protocol and Comparison Scope}

\paragraph{RoboCasa evaluation protocol.}
The main evaluations use \texttt{target} environments and a horizon multiplier of 1.5. The ten-episode-per-task evaluations use seeds 7--16. Each composition group contains sixteen tasks. Main-table compositions use ten episodes per task; atomic evaluations use ten except for the latent-action encoders, which use fifty. The SigLIP history control uses fifty episodes per task in all three groups. The rollout software is RoboCasa 1.0.1, except for VideoMAE and the random-past control, which use version 1.0.0 with the fixture-determinism fix, and the SigLIP history control, which uses version 1.0.0. The \texttt{pretrain} environment split is evaluated separately using the same task-novelty groups.

\paragraph{Evaluation provenance and comparison scope.}
Task identities and the starting seed are shared across the reported comparisons, but historical runs do not always instantiate identical initial scenes. Some checkpoint choices considered rollout performance together with validation loss; additional evaluated checkpoints are reported in Table~\ref{tab:additional-checkpoints}. The SigLIP full evaluation includes the seeds used for its checkpoint screening and is not an independent selection holdout. The feature-only and action-history-only input controls use different update counts. Their target evaluations have one scene-description mismatch; the additional pretrain evaluations also differ in initial scenes. VideoMAE completes 180 atomic and 320 composite episodes with zero execution errors; each composite group contains 160 episodes. The latent-action comparisons differ in interface, pretraining, and atomic trial count, and have six known scene-metadata mismatches. Results are therefore reported by checkpoint, task group, and environment split rather than treated as isolated interventions on one factor.

\FloatBarrier
\section{Additional RoboCasa Results}
\label{sec:checkpoint-sensitivity}

\subsection{Recent Windows and Checkpoint Results}
\additionalcheckpointstable
Table~\ref{tab:additional-checkpoints} lists the complete target-environment results for the parent and recent-window JEPA configurations. Main-table V-JEPA2 uses the eight-frame 27k EMA checkpoint. Input and route identities are given in Appendix~\ref{sec:implementation}. The two-frame 29k and eight-frame 27k models have lower validation loss than their 50k and 21k counterparts, respectively; selection also considered rollout results. For sixteen-frame V-JEPA2, 26k yields higher atomic success (61.11\% versus 56.11\%), while 37k yields higher seen-composition success (15.00\% versus 12.50\%). Both achieve 11/160 unseen successes.

The four-frame branch uses four past observations, paired executed actions, and 392 JEPA tokens. Both 35k and 58k EMA checkpoints are evaluated in each environment split. The later checkpoint has slightly lower validation loss (0.06978 versus 0.06985), but its performance advantage varies by task group and environment split.

\subsection{Pretrain-Environment Comparisons}
\pretrainenvironmentstable

\paragraph{Pretrain environments.}
Table~\ref{tab:pretrain-environments} compares the frozen parent with five V-JEPA2 configurations on the same 50 tasks in RoboCasa's \texttt{pretrain} environments, retaining the task-novelty groups defined against the 300-task training set. Each row completes 500 episodes without execution errors and uses the rollout settings in Appendix~\ref{sec:implementation}. Eight-frame 27k has the highest total and seen-composition counts in this comparison. Four-frame 35k has higher atomic success, and sixteen-frame 37k has one more unseen-composition success. The same eight-frame checkpoint obtains 46/320 compositional successes in each environment split, compared with 11/320 for the parent in \texttt{target} and 13/320 in \texttt{pretrain}. Matching aggregate counts do not imply matching episodes or task-wise outcomes; scene comparability is discussed in Appendix~\ref{sec:implementation}.

\pretraininputroutestable

\paragraph{Input content across task groups.}
Table~\ref{tab:pretrain-input-routes}a extends the visual/action comparison to all three task groups in \texttt{pretrain} environments. Visual-only JEPA conditioning achieves 31/160 seen and 12/160 unseen successes, compared with 22/160 and 7/160 for action history alone. The combined visual--action branch obtains 26/160 and 15/160. Thus, JEPA visual features retain compositional benefits without historical-action input, while the combined input does not rank first in every group.

\compositiontaskstable
\historyorganizationtable

\paragraph{Injection routes across environments.}
Table~\ref{tab:pretrain-input-routes}b reports the completed \texttt{pretrain} evaluation of direct AE and masked-prefix conditioning. Direct AE conditioning achieves 85/180 atomic and 24/160 seen successes, compared with 82/180 and 19/160 for the masked prefix; both reach 7/160 unseen successes. The masked route improves composition success over the parent but does not reproduce its atomic gain observed in \texttt{target}. The retained atomic benefit discussed in Sec.~5.4~(main paper) therefore pertains to the target evaluation.

\subsection{Persistent History}
Table~\ref{tab:history-organization} compares the recent window with two forms of persistent history. Recurrent JEPA memory obtains 56.56\% atomic, 14.38\% seen-composition, and 6.88\% unseen-composition success. The recent-eight-frame model obtains 55.56\%, 21.25\%, and 7.50\%, respectively. These results show that a recent window can retain compositional gains without recurrent state. The comparison spans different interfaces and pretrained encoders; the one-episode unseen difference does not establish a reliable ranking.

\subsection{Per-Task Compositional Results}
Table~\ref{tab:composition-task-results} reports every evaluated composition. The eight-frame JEPA model improves the observed success count on 13/16 seen and 7/16 unseen tasks, tying the parent on the other tasks. The number of tasks with at least one success rises from 6 to 14 for seen compositions and from 1 to 7 for unseen compositions. These are descriptive counts from ten episodes per task, not claims of task-wise statistical significance.

\Needspace{14\baselineskip}
\subsection{Interpreting Compositional Success}
\label{sec:composition-diagnostic}

Full-task success depends on both reliable execution of individual operations and transitions between them. An increase in this metric does not identify which component improved. The standalone atomic tasks are not a matched decomposition of the evaluated RoboCasa compositions, so their success rates cannot isolate these effects. Our aggregate evaluations show improved compositional performance but do not quantify the separate contributions of operation execution and skill transitions.

\FloatBarrier
\section{LIBERO and Real-World Details}
\label{sec:auxiliary-implementation}

\subsection{LIBERO}

The LIBERO branch uses the past-eight-frame interface: 784 tokens of width 1280, paired executed-action embeddings, and 87,638,016 trainable parameters. Its adapter is initialized independently with seed 17 and does not inherit the RoboCasa adapter or optimizer. It retains the LIBERO parent and action normalization. The base policy acts alone until a valid observation window is available.

The LIBERO data contain 1,653 training and 40 validation trajectories across the 40 configured tasks. The parent uses seven-dimensional native actions and ten-step prediction chunks.

Our LIBERO evaluation uses 50 episodes for each of ten tasks in Spatial, Object, Goal, and LIBERO-10, giving 500 episodes per suite and 2,000 in total. Table~4~(main paper) compares our eight-frame model with the publicly reported $\pi_{0.5}$ baseline. Equal suite sizes make the four-suite mean equal to the pooled episode success rate.

\Needspace{12\baselineskip}
\subsection{Real-World Adaptation and Task Details}
\realworldtasktable

\paragraph{Policy adaptation.}
All four policies---$\pi_{0.5}$ and eight-frame JEPA under atomic-only and mixed training---are evaluated using 15,000-update EMA checkpoints and English instructions. In both training settings, the baseline updates its AE, while JEPA updates both the AE and its conditioning interface. The VLM and JEPA encoder remain frozen. The base policy receives current front and wrist RGB images; the JEPA interface receives eight past front-view frames.

\Needspace{10\baselineskip}
\paragraph{Demonstrations and initialization.}
The atomic pool contains 259 clips (151 forward and 108 temporally reversed). Mixed training adds 24 complete exchange clips (17 forward and seven reversed). These counts include temporal augmentation. Under atomic-only training, both policies share the AE initialization and normalization; the JEPA interface is initialized from DROID pretraining~\cite{droid}, which updates only the interface with the base policy and encoder frozen.

\newpage
\paragraph{Optimization.}
Both settings use AdamW with batch size 64, $\beta=(0.9,0.95)$, $\epsilon=10^{-8}$, weight decay $10^{-10}$, gradient clipping at 1.0, and EMA decay 0.99. Forward and reversed clips are sampled with probabilities 0.6 and 0.4. Peak learning rates are $2.5\times10^{-5}$ for the AE and $5\times10^{-5}$ for the JEPA interface. Atomic-only training uses 500 warmup updates and cosine decay to 10\% of the peak over 10,000 updates, then continues at those terminal rates without further warmup. Mixed training uses 500 warmup updates and the same decay ratio over a 20,000-update schedule. All reported evaluations use the 15,000-update checkpoint, independently of these schedule lengths.

\paragraph{Real-world evaluation protocol.}
An atomic trial succeeds when the instructed transfer is completed. An object-exchange trial succeeds when all three instructed operations are completed and the objects occupy their exchanged plate locations. Timeout is not used as a failure criterion. Repeated ineffective motion without task progress, protective stops, and other execution failures are counted as failures. Initial object arrangements are randomized across comparison trials and reproduced for both policies within each paired comparison.

\Needspace{8\baselineskip}
\paragraph{Object-exchange instruction.}
Table~\ref{tab:real-world-task-results} reports all evaluated object--operation pairs and the object-exchange results from Sec.~5.6~(main paper). Each exchange is executed under a single instruction specifying three ordered operations. An illustrative English instruction corresponding to the task annotations is: ``First take the pepper out of the purple plate, then move the orange-capped green tube from the light-green plate into the purple plate, and finally place the pepper into the light-green plate.'' The first operation temporarily places the pepper on the table. Figure~5~(main paper) shows a teleoperated demonstration of this sequence.

\section{Machine-Readable Results}
\label{sec:supplement-media}

Six CSV files reproduce Tables~\ref{tab:additional-checkpoints}--\ref{tab:real-world-task-results}, retaining the reported counts, denominators, and rounded percentages. Empty entries denote unevaluated settings, not zero success. The files contain aggregate results rather than per-episode logs; Table captions describe the reported quantities.

\begin{itemize}
\item Table~\ref{tab:additional-checkpoints}: \texttt{recent\_and\_merged\_checkpoints.csv}.
\item Table~\ref{tab:pretrain-environments}: \texttt{pretrain\_environments.csv}.
\item Table~\ref{tab:pretrain-input-routes}: \texttt{pretrain\_inputs\_and\_routes.csv}.
\item Table~\ref{tab:composition-task-results}: \texttt{composition\_per\_task.csv}.
\item Table~\ref{tab:history-organization}: \texttt{persistent\_history.csv}.
\item Table~\ref{tab:real-world-task-results}: \texttt{real\_robot\_per\_task.csv}.
\end{itemize}

\FloatBarrier
{\small
\bibliographystyle{ieeenat_fullname}
\bibliography{references}
}
\end{document}